\documentclass{article}

\usepackage[dblblindworkshop,final]{neurips_2026}
\workshoptitle{VLM4RWD}

\usepackage[utf8]{inputenc}
\usepackage[T1]{fontenc}
\usepackage{hyperref}\hypersetup{pdftitle={Looking Is Not Grounding: Better-Localized Attention Does Not Ensure Grounded VLM Behavior}, pdfauthor={Alexander Brady, Tim Eilers, Junling Wang, Mubashara Akhtar}}
\usepackage{url}
\usepackage{booktabs}
\usepackage{amsfonts}
\usepackage{microtype}
\usepackage{xcolor}
\usepackage{graphicx}
\usepackage{amsmath, amssymb, mathtools, amsthm}
\usepackage[capitalize,noabbrev]{cleveref}    % keep AFTER hyperref
\usepackage{fontawesome5}  % preamble

\usepackage{tikz}
\usetikzlibrary{arrows.meta}

\title{Looking Is Not Grounding: Better-Localized Attention Does Not Ensure Grounded VLM Behavior}

\newcommand{\authorcell}[1]{\parbox[t]{0.4\textwidth}{\centering #1}}
\author{%
  \authorcell{Alexander Brady\thanks{Equal contribution.} \\ \mdseries ETH Zurich \\ \texttt{bradya@ethz.ch}}
  \And \authorcell{Tim Eilers\footnotemark[1] \\ \mdseries ETH Zurich \\ \texttt{teilers@ethz.ch}}
  \AND \authorcell{Junling Wang \\ \mdseries ETH Zurich \\ \texttt{junling.wang@ai.ethz.ch}}
  \And \authorcell{Mubashara Akhtar \\ \mdseries ETH Zurich \\ \texttt{mubashara.akhtar@ai.ethz.ch}}
}

\begin{document}
\maketitle
\setcounter{footnote}{0}

\begin{abstract}
Attention maps are widely used as indicators of visual grounding in vision-language models (VLMs), but it remains unclear whether better-localized attention corresponds to better use of visual evidence. We ask whether improving attention localization itself improves visual grounding, using a controlled post-training intervention on LLaVA-1.5-7B: an auxiliary objective that supervises text-to-image attention with dense grounding annotations, while the rest of training is held fixed. The objective increases chance-normalized attention mass on referenced objects by up to $12{\times}$ over the base model, with similarly large gains in complementary localization metrics, whereas a matched fine-tuning-only control remains near the base model. However, across a wide set of grounding-sensitive benchmarks, the aligned models show no consistent performance improvement over this control. Similarly, steering attention toward wrong regions moves it off the referenced objects but leaves performance unchanged. Together with mechanistic analyses of where the supervision is absorbed, our results show that attention localization can be substantially improved without any gain in grounded behavior. Thus, better-localized attention maps are not sufficient evidence of greater grounding competence. Our code is available at \href{https://github.com/timisu/saliency-alignment}{\faGithub\ \texttt{timisu/saliency-alignment}}.
\end{abstract}

\section{Introduction}
\label{sec:introduction}
\begin{figure}[t]
\centering
\resizebox{\textwidth}{!}{%
    \input{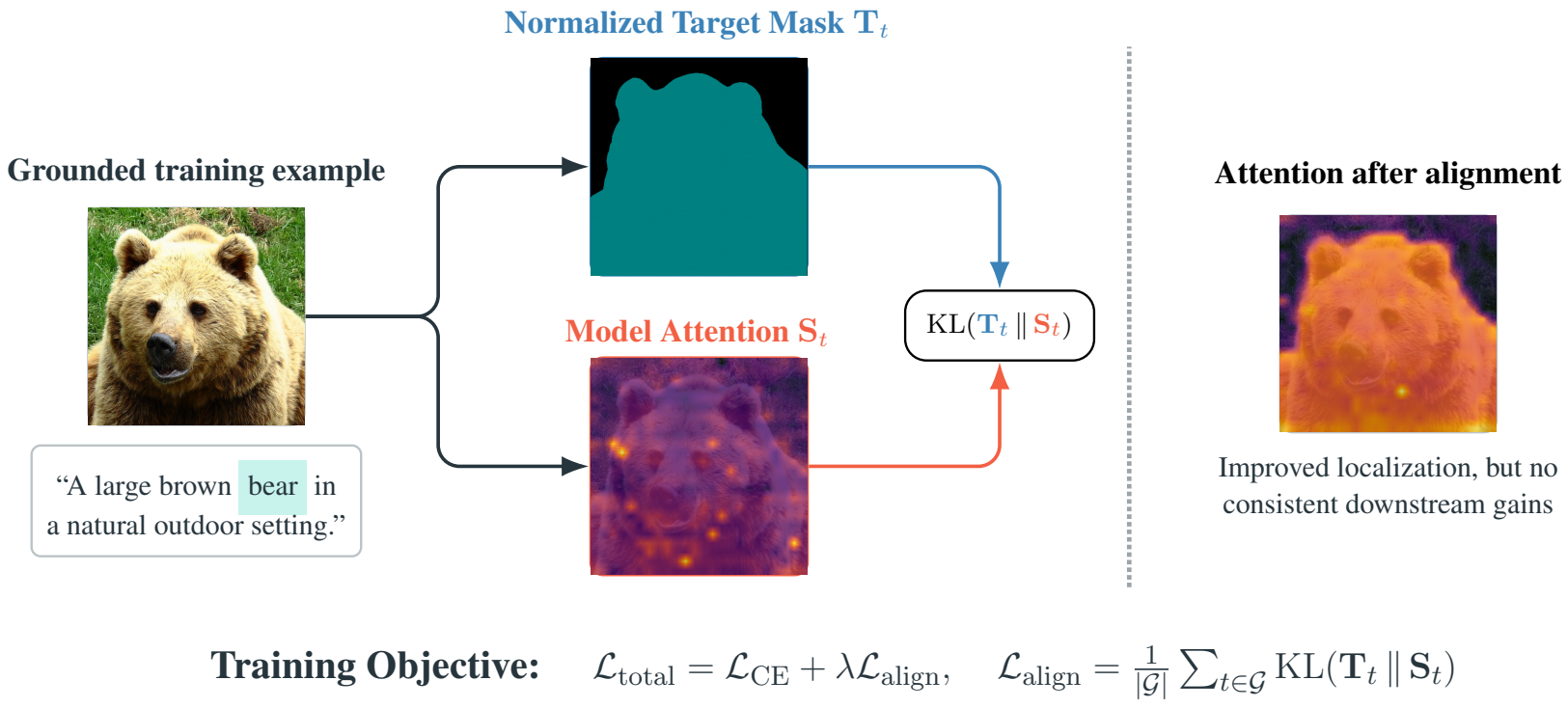}
}
\caption{Overview of our attention-supervision approach. In addition to the standard captioning objective, each grounded token $t$ is supervised by aligning its text-to-image attention $\mathbf{S}_t$ with a uniform target $\mathbf{T}_t$ derived from the annotated object mask via an auxiliary forward-KL term.}
\label{fig:method}
\end{figure}

As vision-language models (VLMs) are increasingly considered for high-stakes settings, understanding which visual evidence supports their predictions is necessary to assess their reliability~\citep{dang2024explainable}. Text-to-image attention maps are widely used as proxies for this evidence, particularly when studying visual grounding (i.e., whether predictions depend on relevant visual evidence rather than learned priors), interpreting model behavior, and diagnosing failures~\citep{stan2024lvlm}. This use implicitly assumes that where a model attends reflects the evidence it relies on.

Yet VLM attention is often poorly localized, concentrating on backgrounds, image borders, or visually salient distractors rather than task-relevant regions~\citep{kangsee,zhao2025mca}. VLMs have also been shown to rely on shortcut correlations and dataset priors instead of relevant visual evidence~\citep{lee2025vlind,lin2023revisiting}. Such shortcomings have motivated methods that improve attention localization, with prior work linking better-localized attention to answer correctness and reporting accompanying downstream gains~\citep{sun2026encore,gong2026saliency}. However, recent studies show that models can attend to the relevant visual evidence and still answer incorrectly~\citep{liu2026seeing,mann2026reliability,liu2026aligning}. Earlier VQA research similarly found that relevant attention need not imply correct predictions, and that gains from grounding interventions need not stem from improved grounding itself~\citep{ray2021generating,shrestha2020visual}.

This raises a central question: \emph{Does improving attention localization lead to better-grounded behavior, or can attention and downstream performance change independently?} Existing interventions often modify attention alongside other aspects of training or inference, making it difficult to attribute downstream gains specifically to improved localization~\citep{li2025instruction,dalal2026constructive,yoon2025visual}. To investigate this, we post-train a VLM with an auxiliary objective that aligns token-conditioned visual attention with annotated object regions.

Our intervention substantially improves attention localization. Attention mass on referenced objects increases by an order of magnitude relative to the base model, with consistent improvements across complementary localization metrics. Yet these gains do not improve downstream performance. Across grounding-sensitive benchmarks spanning counting, spatial reasoning, hallucination, and multimodal reasoning, aligned models achieve accuracy broadly comparable to that of matched fine-tuning-only controls trained on the same data without the alignment objective. A wrong-target control, which directs attention away from the referenced objects, likewise leaves performance unchanged.

Together, these results reveal a separation between measured attention localization and grounded behavior: attention can be redirected toward or away from referenced objects without corresponding changes in downstream performance. In our setting, improved attention localization alone is thus insufficient for better performance on grounding-sensitive tasks and should not be taken as evidence of greater grounding competence.

Our contributions are threefold:
\begin{itemize}
    \item We introduce a controlled attention-supervision intervention that improves the localization of token-conditioned visual attention without modifying the model architecture.
    \item We show that large improvements in attention localization do not yield consistent gains on a broad suite of grounding-sensitive benchmarks, while a wrong-target control similarly shifts attention away from referenced objects without affecting downstream performance.
    \item We show that attention localization is highly supervisable and can be induced through a small language-model update: a rank-$4$ LoRA update training approximately $0.1\%$ of the model parameters reaches comparable localization performance to full fine-tuning.
\end{itemize}

\section{Related Work}
\label{sec:relatedwork}
\textbf{Attention Localization in VLMs.} 
Whether attention weights explain a model's predictions has been debated at length in NLP~\citep{jain2019attention,wiegreffe2019attention}. A growing body of work studies the spatial structure of text-to-image attention in VLMs as a window into visual grounding. Visual attention is often spatially mislocalized and may concentrate on prompt-independent visual ``sink'' tokens rather than task-relevant regions~\citep{kangsee}. Importantly, localization varies considerably across attention heads, with grounding-relevant signals concentrated in a small subset of specialized heads~\citep{kang2025your}. Attention also exhibits systematic spatial biases. \citet{zhao2025mca} identify a position-dependent bias toward particular image regions induced by the interaction between visual token ordering and positional encoding, and \citet{li2025instruction} find that VLMs may over-attend to image tokens that are irrelevant to the instruction. Aggregate visual attention is thus neither uniformly localized nor uniformly informative about grounding.

\textbf{Localization and Answer Correctness.}
The relationship between visual attention and downstream performance remains unclear. Greater overlap between visual attention and task-relevant objects has been associated with successful spatial reasoning~\citep{chenspatial}, while attention concentration has been linked to grounding quality and answer accuracy~\citep{sun2026encore}. More broadly, visual-attention allocation has been associated with multimodal reasoning performance~\citep{luo2026narrow}.

Yet these associations do not imply that localization is sufficient for correct predictions. \citet{liu2026seeing} show that VLMs can localize relevant visual evidence but still produce incorrect answers, and \citet{liu2026aligning} attribute this gap to subsequent information flow within the model. \citet{mann2026reliability} further show that structural properties of visual attention are nearly uncorrelated with answer correctness across VLM families, despite the causal role of attention in extracting visual information. This distinction also has precedent in earlier VQA work: \citet{shrestha2020visual} show that performance gains from grounding interventions can persist even when meaningful grounding cues are replaced with nonsensical ones, suggesting that the gains need not stem from improved grounding. These findings separate \emph{localizing} relevant visual evidence from \emph{using} it to produce correct answers.

\textbf{Attention-Guided Interventions.}
Several inference-time methods aim to improve VLM performance by redistributing attention away from visual sink tokens, adapting attention concentration to model confidence, suppressing irrelevant visual information, or modifying cross-modal information flow~\citep{kangsee,chenspatial,li2025instruction,liu2026aligning}. Others use attention to improve counting or guide visual input transformation~\citep{sengupta2025can,dalal2026constructive}. Although these approaches report downstream improvements, they often alter attention alongside decoding, information routing, or visual inputs, making it difficult to isolate the effect of localization.

Training-time approaches instead incorporate attention or attribution signals into optimization objectives. HINT~\citep{selvaraju2019taking} aligns gradient-based feature importance with human attention to reduce reliance on language priors, while \citet{chefer2022optimizing} optimize relevance maps of Vision Transformers toward foreground regions and improve robustness. More recently, \citet{gong2026saliency} reward saliency overlap with annotated objects and report gains in faithfulness, interpretability, and task performance. \citet{sun2026encore} instead regularize cross-modal attention entropy to concentrate attention on relevant visual tokens. In NLP, \citet{pruthi2020learning} show that suppressing attention to selected tokens need not reduce reliance on them or affect accuracy. Our wrong-target control finds an analogous dissociation in VLMs: directing attention away from referenced objects leaves downstream performance unchanged.

Most closely related, \citet{esmaeilkhani2026direct} augment next-token prediction with a KL objective that aligns answer-token attention with task-relevant visual regions, reporting improvements in both localization and accuracy. Their evaluation is primarily on held-out examples from the domains used for attention-supervised training. Evaluating on independent grounding-sensitive benchmarks, we instead find substantial localization gains without accompanying downstream improvements, suggesting that improved localization alone is insufficient for broader gains in grounded behavior.

\section{Method}
\label{sec:method}
To investigate whether improved attention localization translates into better-grounded behavior, we augment standard captioning training with an objective that aligns token-conditioned visual attention with annotated object regions. The model architecture and captioning objective remain unchanged. Figure~\ref{fig:method} provides an overview.

\subsection{Problem Setup}
\label{sec:problem}

We consider an autoregressive VLM that generates a caption for an image $\mathbf{I}$. The vision encoder represents $\mathbf{I}$ as a sequence of visual patch tokens $\{v_i\}_{i=1}^{N}$, which are projected into the language decoder's embedding space. Given the image and the preceding caption tokens, the decoder predicts each token of the caption $\mathbf{w}=(w_1,\ldots,w_T)$ under the standard captioning objective.

Training captions are additionally paired with token-level grounding annotations. Let $\mathcal{G}\subseteq\{1,\ldots,T\}$ denote the set of grounded token positions. For each $t\in\mathcal{G}$, the annotation identifies one or more image segments referred to by $w_t$. We take the union of these segments to form a binary mask $\mathbf{M}_t\in\{0,1\}^{H_\text{img}\times W_\text{img}}$, where $M_{t,ij}=1$ if pixel $(i,j)$ belongs to the annotated referent and $0$ otherwise. Masks are defined on the central square of the image that the vision encoder processes; grounded tokens whose referent lies entirely outside this square are excluded from $\mathcal{G}$. When a grounded mention is split into multiple subword tokens, each token inherits the same mask.

\subsection{Attention-Derived Saliency Maps}
\label{sec:saliency}

For each grounded caption token $w_t$, we extract the attention from its decoder position to the $N$ visual patch tokens. Let $\mathbf{q}^{(\ell,h)}_t$ and $\mathbf{k}^{(\ell,h)}_p$ denote the query of $w_t$ and the key of visual patch $p$ at decoder layer $\ell$ and attention head $h$ (after positional encoding), and let $d$ be the head dimension. We compute the pre-softmax attention scores $s_{t,\ell,h,p}=\mathbf{q}^{(\ell,h)}_t\!\cdot\mathbf{k}^{(\ell,h)}_p/\sqrt{d}$ and average them uniformly over all $L$ decoder layers and $H$ attention heads:

\begin{equation}
a_{t,p} = \frac{1}{L H}
\sum_{\ell=1}^{L}
\sum_{h=1}^{H}
s_{t,\ell,h,p}.
\end{equation}

We reshape $\mathbf{a}_t\in\mathbb{R}^{N}$ onto the vision encoder's patch grid, bilinearly upsample it to the resolution of the grounding annotations, and apply a spatial softmax to obtain a normalized saliency distribution:

\begin{equation}
S_{t,ij}=\frac{\exp(\widetilde{a}_{t,ij})}{\sum_{i',j'}\exp(\widetilde{a}_{t,i'j'})},\qquad\sum_{i,j} S_{t,ij}=1,
\end{equation}

where $\widetilde{\mathbf{a}}_t$ is the upsampled map.

The same map $\mathbf{S}_t$ enters the alignment loss and every localization metric. Because the decoder position used to construct $\mathbf{S}_t$ has already observed $w_t$, its attention may differ from that used to predict the token. To test whether our findings depend on this choice, Appendix~\ref{app:predicting} repeats the main experiments using attention from the preceding position ($t-1$), which predicts $w_t$.

\subsection{Saliency Alignment Objective}
\label{sec:objective}

For each grounded token $t\in\mathcal{G}$, we normalize its binary grounding mask to obtain a target distribution that assigns equal probability to every annotated pixel:

\begin{equation}
\mathbf{T}_t=\frac{\mathbf{M}_t}{|\mathbf{M}_t|}.
\end{equation}

We align the attention-derived saliency distribution with this target using the forward KL divergence:

\begin{equation}
\mathcal{L}_{\mathrm{align}}=\frac{1}{|\mathcal{G}|}\sum_{t\in\mathcal{G}}\mathrm{KL}\!\left(\mathbf{T}_t\,\|\,\mathbf{S}_t\right).
\end{equation}

The uniform target and forward KL encourage attention to cover the full annotated referent rather than concentrate on its most discriminative regions, penalizing low saliency at any annotated location. The resulting objective combines the alignment loss with the standard autoregressive captioning loss:

\begin{equation}
\mathcal{L}_{\mathrm{total}}=\mathcal{L}_{\mathrm{CE}}+\lambda\mathcal{L}_{\mathrm{align}},
\end{equation}

where $\lambda$ controls the strength of attention supervision.

\section{Experimental Setup}
\label{sec:experiment}
\subsection{Model, Data, and Grounding Supervision}
\label{sec:setup}

We evaluate our method on LLaVA-1.5-7B~\citep{liu2024improvedbaselinesvisualinstruction}, a widely used open VLM with a simple vision-encoder–projector–decoder architecture that provides direct access to text-to-image attention. We post-train on COCONut-PanCap~\citep{deng2025coconut}, which pairs COCO images~\citep{lin2015microsoftcococommonobjects} with detailed captions and token-level links to panoptic segments. We reserve the final $10{,}000$ annotated images as a deterministic validation split and use the remainder for training. Unless otherwise stated, the vision encoder and multimodal projector are frozen and only the language decoder is trained; \Cref{sec:analysis} compares alternative choices. We set $\lambda{=}0.5$, based on localization and validation cross-entropy on the held-out COCONut split (see Appendix~\ref{app:lambda}). Full optimization and hardware details are provided in Appendix~\ref{app:training}.

\subsection{Study Design}
\label{sec:regimes}

Our primary comparison examines whether improved attention localization translates into better downstream visual grounding. We compare our attention-supervised model against a control trained using the same data, initialization, random seed, captioning objective, and optimization settings, differing only in the inclusion of the attention-alignment loss ($\lambda{=}0.5$ vs.\ $\lambda{=}0$).

We additionally vary training duration from $0.25$ to approximately $3$ epochs, producing models with varying degrees of localization. If improved localization is sufficient for better-grounded behavior, performance should increase as localization strengthens; substantial localization gains without corresponding improvements would suggest otherwise.

Finally, we train two wrong-target controls to examine whether downstream behavior depends on the target of attention supervision. Under identical training settings, one replaces each token's grounding mask with a mask from another image in the batch, while the other rotates each mask by $180^\circ$.

\subsection{Evaluation}
\label{sec:metrics}

We evaluate each model along two axes: \emph{intrinsic attention localization}, which measures whether saliency moves onto annotated regions, and \emph{downstream behavior}, which measures whether these changes translate into improved visual capabilities.

\textbf{(1) Intrinsic localization.}
We report three complementary token-level metrics on the held-out COCONut-PanCap split: \emph{Attention Mass Ratio (AMR)}, the fraction of saliency mass within the target mask divided by the mask's area fraction, an area-normalized variant of relevance mass accuracy~\citep{arras2022clevr}; \emph{Average Precision (AP)}, which measures how well saliency ranks pixels inside the target above those outside it~\citep{choe2020evaluating}; and \emph{Normalized Scanpath Saliency (NSS)}, which measures within-mask saliency relative to the map's spatial mean and variance~\citep{bylinskii2018different}. Metrics are computed for each grounded token, averaged within an image, and then averaged over the held-out images. Formal definitions are provided in Appendix~\ref{app:metrics}.

\textbf{(2) Downstream evaluation.} 
We evaluate capabilities most plausibly affected by visual localization: counting with CountBench~\citep{paiss2023teaching}, spatial reasoning with CV-Bench 2D and CV-Bench 3D~\citep{tong2024cambrian}, general multimodal reasoning with MMStar~\citep{chen2024mmstar} and MMVP~\citep{tong2024mmvp}, low-level salient-object perception with the O3 split of SalBench~\citep{dahou2025salbench}, and hallucination and bias with POPE~\citep{li2023pope} and VLMBias~\citep{vo2026visionlanguagemodelsbiased}. We additionally track validation cross-entropy and next-token accuracy on the held-out captioning split to verify that attention supervision does not degrade the underlying language-modeling objective. Benchmark and evaluation details are given in Appendix~\ref{app:breakdown}.

We further examine the relationship between attention localization and correctness at the example level using $1{,}927$ TallyQA counting questions~\citep{acharya2019tallyqa} on COCO images, with ground-truth counts ranging from $1$ to $9$. For each question, we measure AMR, AP, and NSS for the queried object. We additionally test whether localization predicts correctness within each model, controlling for count and mask area, and whether changes in localization across models predict changes in correctness on the same question.

\section{Results}
\label{sec:results}

\begin{figure}[t]
\centering
\includegraphics[width=\textwidth]{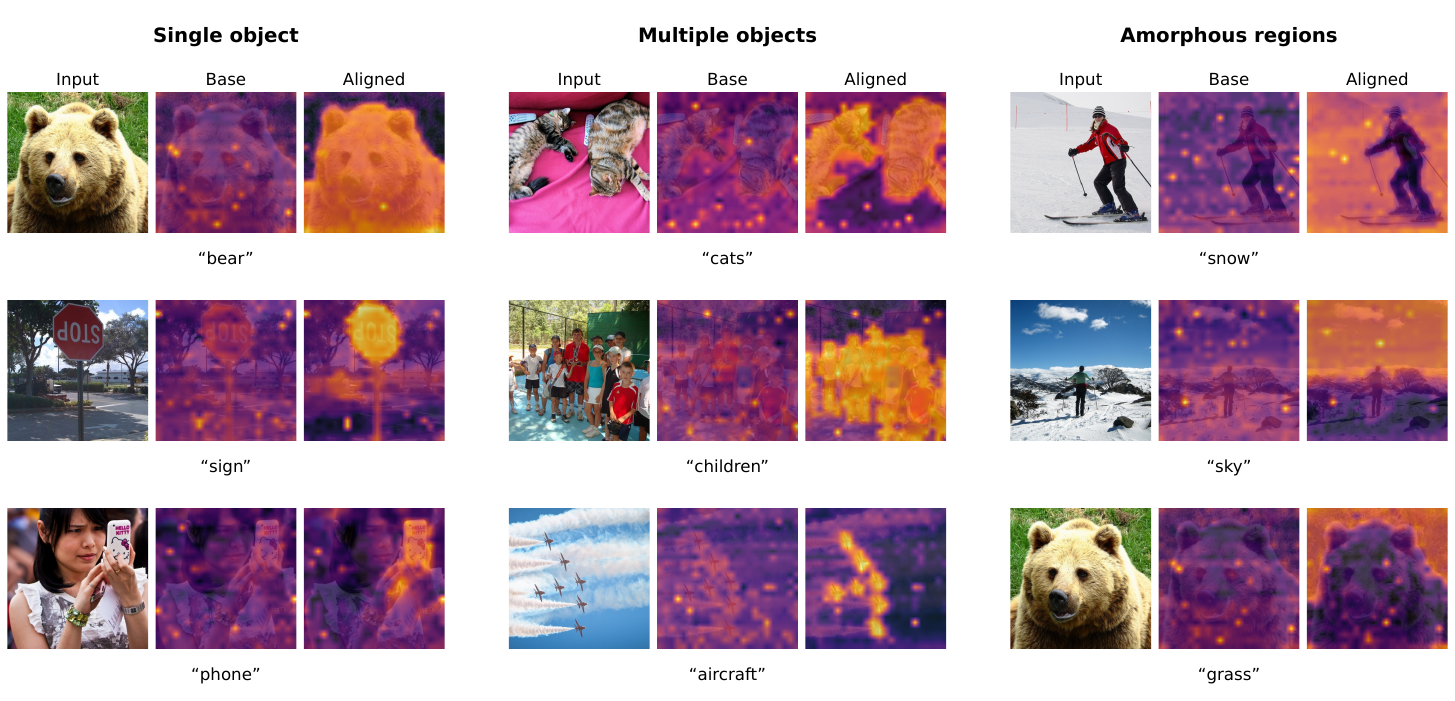}
\caption{Saliency maps before and after $2{,}400$-step alignment for the quoted caption token, on COCO val2017 images~\citep{lin2015microsoftcococommonobjects}, which are not part of our training data; brighter regions indicate greater attention. Columns are grouped by referent type. For the repeated bear image, the aligned maps for ``bear'' and ``grass'' are near-complementary.}
\label{fig:qual}
\end{figure}

Our experiments ask two questions. First, does explicit attention supervision reliably improve localization beyond fine-tuning alone, and second, do these localization gains translate into improved grounded behavior? We find a clear separation: attention supervision substantially improves intrinsic localization, but these improvements do not produce consistent downstream gains.

\subsection{Attention Supervision Improves Localization}
\label{sec:results-localization}

\begin{figure}[t]
    \centering
    \includegraphics[width=\linewidth]{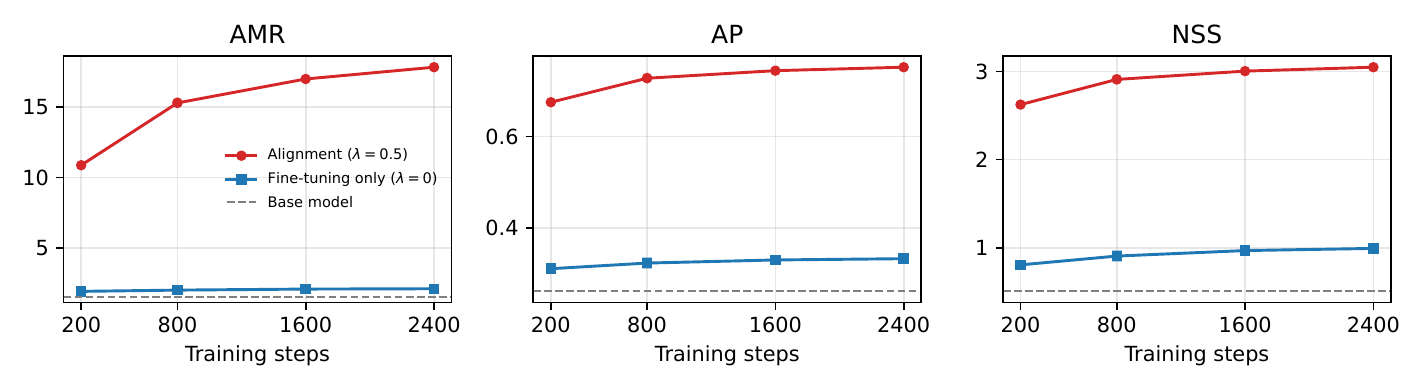}
    \caption{Attention localization across training length. Fine-tuning alone ($\lambda{=}0$) remains near the base model, while alignment ($\lambda{=}0.5$) yields monotonic improvements in AMR, AP, and NSS. Base AP of $0.26$ is above the chance level of $0.18$ (i.e., the mean mask-area fraction).}
    \label{fig:length}
\end{figure}

Figure~\ref{fig:length} compares fine-tuning without attention supervision ($\lambda{=}0$) against aligned models. Fine-tuning alone produces little change from the base model, whereas attention supervision yields large and consistent improvements across all three localization metrics. Reading attention at the predicting position instead gives $3$--$7\%$ lower AMR and NSS with the same trends (see Appendix~\ref{app:predicting}).

The gains increase with training duration: AMR rises from $10.9$ at $200$ steps to $17.8$ at $2{,}400$ steps, AP from $0.67$ to $0.75$, and NSS from $2.62$ to $3.05$. The strongest aligned model reaches approximately $12{\times}$ the base model's AMR of $1.52$. In contrast, the fine-tuning-only controls remain near the base model, so the alignment objective acts as a controlled lever on localization quality.

These gains come at little cost to language-modeling ability.Validation cross-entropy improves with training for both models; the control remains slightly better at matched training lengths (e.g., $1.179$ vs.\ $1.208$ at $800$ steps). Figure~\ref{fig:qual} illustrates the localization gains qualitatively on unseen images: attention that the base model scatters over background and image borders instead concentrates on single referents, spreads across all instances when a token names several objects, and, for amorphous regions such as snow, sky, and grass, covers the region while leaving foreground objects dark.

\subsection{Improved Localization Does Not Transfer to Downstream Behavior}
\label{sec:results-bench}

We next evaluate whether the localization gains transfer to grounding-sensitive benchmarks. As Table~\ref{tab:bench} shows, aligned models remain close to the base model and match fine-tuning-only controls across counting, spatial reasoning, multimodal reasoning, hallucination, and bias benchmarks. Scores fluctuate, but there is no detectable consistent improvement with attention supervision.

Notably, downstream performance remains flat as localization strengthens. For example, the $2{,}400$-step aligned model localizes better than the $800$-step model (AMR $17.8$ vs.\ $15.2$), yet the two show no corresponding separation in aggregate downstream performance. Paired comparisons at $800$ steps (Table~\ref{tab:stats}) show no statistically significant differences in downstream task accuracy between aligned and fine-tuning-only models. The only significant difference from the control is a lower VLMBias bias rate, which also appears in the wrong-target control (see Appendix~\ref{app:control}).

\textbf{Wrong-target control.} Directing attention toward incorrect regions produces the same dissociation. With masks rotated by $180^\circ$, AMR on the true referents falls to $0.89$, below the uniform level of $1$, compared with $15.2$ for the true-mask model. Downstream performance remains broadly comparable to the true-mask and fine-tuning-only models (see Table~\ref{tab:control}). The shuffled-mask control barely fits its targets (AMR $1.02$) and likewise produces no consistent downstream improvement or degradation.

\begin{table}[t]
\centering
\caption{Downstream benchmark suite (\%); higher is better except VLMBias' bias rate ($\downarrow$). Aligned models use $\lambda{=}0.5$.}
\label{tab:bench}
\scriptsize
\setlength{\tabcolsep}{2.5pt}
\begin{tabular}{llccccccccc}
\toprule
Training & Steps & CountBench & CV-2D & CV-3D & MMStar & MMVP & SalBench O3 & POPE & VLMBias & VLMBias bias $\downarrow$ \\
\midrule
Base & -- & 41.5 & 55.7 & 52.3 & 33.5 & 61.3 & 47.2 & 84.0 & 16.6 & 41.9 \\
\midrule
Fine-tuning only & 800 & 39.7 & 56.4 & 52.6 & 35.7 & 59.7 & 46.7 & 84.1 & 17.0 & 43.7 \\
 & 1600 & 42.4 & 56.7 & 53.1 & 35.5 & 60.3 & 46.8 & 83.8 & 17.2 & 41.2 \\
 & 2400 & 42.2 & 57.1 & 54.3 & 35.5 & 59.0 & 46.5 & 82.9 & 17.1 & 42.7 \\
\midrule
Aligned & 800 & 41.8 & 56.5 & 53.5 & 35.0 & 60.3 & 47.1 & 84.2 & 16.7 & 39.6 \\
 & 1600 & 43.2 & 55.7 & 52.3 & 34.8 & 60.7 & 48.3 & 84.5 & 16.6 & 40.9 \\
 & 2400 & 42.0 & 56.2 & 51.7 & 34.6 & 59.7 & 48.2 & 84.4 & 16.5 & 39.2 \\
\bottomrule
\end{tabular}
\end{table}

\subsection{Localization Only Weakly Predicts Counting Correctness}
\label{sec:results-correlation}

Finally, we examine whether attention localization predicts correctness per question level, using counting questions with annotated object masks. Full analyses appear in Appendix~\ref{app:counting}.

Within models, the relationship is weak. Raw correlations between localization (AMR, AP, or NSS) and correctness are at most $|r|=0.08$, explaining less than $1\%$ of the variance. After adjusting for ground-truth count and mask area, a one-standard-deviation increase in localization is associated with $1.22$--$1.42$ times higher odds of a correct answer for the aligned model, while only AP shows a significant association for the base model.

More importantly, localization improvements do not reliably translate into better counting accuracy on the same questions. On these questions, alignment increases AMR from $1.52$ to $6.18$, while accuracy remains similar (base $53.3\%$ vs.\ aligned $52.6\%$). Per-question changes in AMR, AP, or NSS do not significantly predict changes in correctness (all $p\ge0.12$).

Across all three analyses, attention localization and downstream behavior come apart. Substantial improvements in localization neither yield consistent benchmark gains nor predict improved correctness on individual questions, while directing attention away from referenced objects similarly leaves performance unchanged. In our setting, better-localized attention alone is therefore insufficient evidence of improved grounded behavior.

\section{Analysis and Discussion}
\label{sec:analysis}
Having shown that attention supervision substantially improves localization without consistent downstream gains, we next examine how the model adapts to the alignment objective, focusing on the $800$-step operating point, which achieves approximately $85\%$ of the maximum observed AMR gain.

\begin{table}[t]
\centering
\caption{Component ablation at $800$ training steps ($\lambda{=}0.5$). AMR, AP, and NSS are means over held-out images, with standard deviations in parentheses. We further report AMR's median as its distribution is heavy-tailed. Language-model-only training recovers nearly all localization gains.}
\label{tab:align}
\small
\setlength{\tabcolsep}{4pt}
\begin{tabular}{lccccc}
\toprule
Trainable components & AMR & AMR median & AP & NSS & val-CE $\downarrow$ \\
\midrule
Base            & 1.52 (0.5)  & 1.42  & 0.26 (0.13) & 0.51 (0.47) & -- \\
Projector only  & 2.35 (1.1)  & 2.10  & 0.38 (0.14) & 1.46 (0.81) & 1.790 \\
LM only         & 15.2 (16.6) & 11.0  & 0.73 (0.15) & 2.91 (1.42) & 1.208 \\
LM + projector  & 15.6 (17.1) & 11.1  & 0.73 (0.15) & 2.93 (1.43) & 1.204 \\
\bottomrule
\end{tabular}
\end{table}

\textbf{Localization is learned primarily by the language model.}
\label{sec:results-components}
As shown in Table~\ref{tab:align}, updating the language model alone recovers nearly the full localization gain of updating both the language model and projector (AMR $15.2$ vs.\ $15.6$). In contrast, updating only the projector yields smaller gains and substantially worse held-out cross-entropy. Thus, the alignment objective is accommodated primarily through changes to the language model, with little additional benefit from updating the projector.

\textbf{A small, structured update is sufficient.}
\label{sec:analysis-where}
\label{sec:results-lora}
The update is distributed across the language model but more concentrated across attention heads than layers (Gini up to $0.44$ across heads versus $0.13$ across layers), with similar high-drift heads across training configurations (Appendix~\ref{app:drift}). Moreover, rank-$4$ LoRA~\citep{hu2022lora} reaches localization comparable to full fine-tuning while training only ${\sim}0.1\%$ of parameters, albeit using a $10{\times}$ higher learning rate (Appendix~\ref{app:lora}). Together, these results suggest that localization can be altered through a small, structured update rather than broad model adaptation.

\textbf{Localization can change without a detectable change in behavior.}
\label{sec:analysis-decoupling}
These analyses reinforce the separation between attention localization and downstream performance. A small language-model update can substantially improve localization without accompanying gains in grounded behavior, and wrong-target supervision moves attention away from referenced objects without changing performance. Finally, increasing the alignment weight to $\lambda{=}5$ improves localization while degrading validation and downstream performance (Appendix~\ref{app:lambda}), demonstrating that stronger localization can even coexist with worse task performance.

\section{Limitations}
\label{sec:limitations}
Our conclusions are limited to the intervention and setting studied here. We evaluate a single model family, LLaVA-1.5-7B, on one training distribution, using a particular attention-supervision objective. Other models, datasets, or interventions, including inference-time attention steering, may couple localization and downstream behavior differently.

\section{Conclusion}
\label{sec:conclusion}
We investigated whether improving attention localization alone improves visual grounding in VLMs. In a controlled post-training intervention on LLaVA-1.5-7B, dense attention supervision increased attention mass on referenced objects by roughly $12{\times}$ over the base model, while matched fine-tuning-only controls remained near baseline. The update was concentrated in a reproducible set of language-model attention heads and recoverable with a rank-$4$ adapter. However, stronger localization did not produce consistent gains in counting, spatial reasoning, hallucination, or broader multimodal benchmarks. Supervising attention toward wrong regions moved it off the referenced objects, again without changing performance. These results show that attention localization can be substantially improved without improving grounded behavior, and that sharper attention maps should not be treated as a standalone proxy for grounding competence. The resulting maps may nevertheless be a useful diagnostic, as they are explicitly aligned with grounding annotations; evaluating their reliability for interpretation and debugging remains future work.

\begin{ack}
This research was supported by the ETH AI Center through a doctoral fellowship to Junling Wang, and by the Swiss AI Large Grant SCR1089274. We thank Tilman Sieber for helpful discussions.
\end{ack}

\bibliography{references}
\bibliographystyle{abbrvnat}

%%%%%%%%%%%%%%%%%%%%%%%%%%%%%%%%%%%%%%%%%%%%%%%%%%%%%%%%%%%%%%%
% APPENDIX
%%%%%%%%%%%%%%%%%%%%%%%%%%%%%%%%%%%%%%%%%%%%%%%%%%%%%%%%%%%%%%%
\newpage
\appendix

\section{Implementation Details}
\label{app:training}
All experiments fine-tune the \texttt{llava-hf/llava-1.5-7b-hf} checkpoint on grounded COCONut-PanCap captions using the prompt \emph{``Describe the image in detail.''} and the original caption as the target. Unless otherwise noted, we use AdamW with learning rate $2{\times}10^{-5}$, no weight decay, bf16 mixed precision, gradient checkpointing, and cosine learning-rate decay with $3\%$ linear warmup. Training uses FSDP across four GH200 GPUs with an effective batch size of $128$; one epoch of the training split is approximately $766$ steps, so $200$--$2{,}400$ steps correspond to roughly $0.25$--$3$ epochs. Validation is performed every $100$ steps on the held-out split. Attention maps required by the alignment objective are extracted on the fly using eager attention, since fused implementations such as SDPA do not expose the per-head query-key scores. Saliency extraction uses our open-source \texttt{vl-saliency} package (\href{https://github.com/alexander-brady/vl-saliency}{\faGithub\ \texttt{alexander-brady/vl-saliency}}).

\section{Localization Metrics}
\label{app:metrics}
For each grounded token $t$, let $\mathbf{S}_t\in\mathbb{R}^{H\times W}$ denote its normalized saliency map at the annotation resolution and $\mathbf{M}_t\in\{0,1\}^{H\times W}$ its target mask at the same resolution, with $|\mathbf{M}_t|=\sum_{ij}M_{t,ij}$. We evaluate localization using three complementary metrics. Metrics are computed for each grounded token, averaged within an image, and then averaged over the held-out images.

\emph{Attention Mass Ratio (AMR)} measures saliency mass inside the target mask relative to its area fraction:

\begin{equation}
\mathrm{AMR}_t =
\frac{\sum_{ij} S_{t,ij}M_{t,ij}}
{|\mathbf{M}_t|/(HW)}.
\end{equation}

Thus, $\mathrm{AMR}=1$ corresponds to uniform attention, while values above one indicate preferential attention within the target region.

\emph{Average Precision (AP)} treats saliency values as pixel-level scores and the target mask as binary labels. Let $\pi$ order the $HW$ pixels by decreasing saliency (ties broken by pixel index) and let $M_{t,\pi(k)}$ be the label of the $k$-th ranked pixel. AP is the mean precision at the ranks of the positive pixels,

\begin{equation}
\mathrm{AP}_t=\frac{1}{|\mathbf{M}_t|}\sum_{k=1}^{HW} M_{t,\pi(k)}\;\frac{1}{k}\sum_{j=1}^{k} M_{t,\pi(j)},
\label{eq:ap}
\end{equation}

which equals the area under the non-interpolated precision--recall curve. AP measures how well saliency ranks pixels inside the target above those outside it and is invariant to strictly increasing transformations of the scores.

\emph{Normalized Scanpath Saliency (NSS)} measures within-mask saliency after normalizing the map:

\begin{equation}
\mathrm{NSS}_t = \frac{1}{|\mathbf{M}_t|}\sum_{ij}M_{t,ij}\,\frac{S_{t,ij}-\mu_t}{\sigma_t},
\end{equation}

where $\mu_t$ and $\sigma_t$ are the spatial mean and standard deviation of $\mathbf{S}_t$. Positive NSS indicates above-average saliency within the target region.

\section{Loss-Weight Sensitivity}
\label{app:lambda}
We select the alignment-loss weight $\lambda$ through the sensitivity analysis in \Cref{tab:lambda}, evaluated after $200$ training steps. Increasing $\lambda$ produces a clear dose--response relationship in localization, with all three intrinsic metrics improving monotonically over the evaluated range. These gains are accompanied by increasing validation cross-entropy, while downstream performance remains broadly stable through $\lambda{=}1$. At the largest evaluated weight, $\lambda{=}5$, both downstream benchmarks degrade. We choose $\lambda{=}0.5$ as a balanced operating point, providing substantial localization gains while largely preserving validation performance. The two downstream columns are reported for completeness and were not used for selection; no weight in $[0.05, 1]$ improves either benchmark by more than one point over $\lambda{=}0$, so the choice of $\lambda$ does not hide an operating point at which attention supervision helps downstream. All subsequent experiments use $\lambda{=}0.5$.

\begin{table}[h]
\centering
\caption{Loss-weight sensitivity after $200$ training steps. Localization improves monotonically with $\lambda$, while $\lambda{=}0.5$ provides a favorable balance between localization gains and model preservation.}

\label{tab:lambda}
\small
\setlength{\tabcolsep}{4pt}
\begin{tabular}{lcccccc}
\toprule
$\lambda$ & AMR & AP & NSS & val-CE $\downarrow$ & CountBench & CV-2D \\
\midrule
$0$    & 1.90  & 0.31 & 0.81 & 1.284 & 36.9 & 57.6 \\
$0.05$ & 2.64  & 0.41 & 1.43 & 1.283 & 36.0 & 56.7 \\
$0.1$  & 3.91  & 0.50 & 1.84 & 1.289 & 36.9 & 57.4 \\
$0.25$ & 8.06  & 0.63 & 2.41 & 1.303 & 36.0 & 57.1 \\
$0.5$  & 10.86 & 0.67 & 2.62 & 1.318 & 36.3 & 57.2 \\
$1$    & 12.75 & 0.70 & 2.74 & 1.342 & 36.5 & 57.0 \\
$5$    & 14.79 & 0.71 & 2.82 & 1.453 & 34.0 & 55.2 \\
\bottomrule
\end{tabular}
\end{table}

\section{Downstream Evaluation}
\label{app:breakdown}

\paragraph{Benchmarks and evaluation protocol.}
The downstream suite of \Cref{sec:metrics} covers counting (CountBench~\citep{paiss2023teaching}), 2D/3D spatial reasoning (CV-Bench~\citep{tong2024cambrian}), general and fine-grained multimodal ability (MMStar~\citep{chen2024mmstar}, MMVP~\citep{tong2024mmvp}), low-level salient-object perception (the O3 split of SalBench~\citep{dahou2025salbench}, reported as per-category F1), object hallucination (POPE~\citep{li2023pope}, reported as F1), and visual bias (VLMBias~\citep{vo2026visionlanguagemodelsbiased}), which probes whether models rely on memorized priors rather than image evidence. For VLMBias we report accuracy and the bias rate. All downstream evaluations are zero-shot and use the LMMs-Eval harness~\citep{zhang2025lmmseval}.

\paragraph{Results across training variants.}
\Cref{tab:bench_full} extends \Cref{tab:bench} with the component ablations of \Cref{sec:results-components}. Despite large improvements in localization, variants that align the language model remain broadly comparable to the base model and the fine-tuning-only controls, with no consistent downstream gains. Projector-only alignment is the main exception: it degrades performance on several benchmarks, alongside its poor localization and fluency.

\begin{table}[h]
\centering
\caption{Downstream performance across training lengths and component ablations (\%). Aligned variants use $\lambda{=}0.5$; higher is better except bias ($\downarrow$).}
\label{tab:bench_full}
\scriptsize
\setlength{\tabcolsep}{3pt}
\begin{tabular}{lcccccccccc}
\toprule
Variant & Steps & CountBench & CV-2D & CV-3D & MMStar & MMVP & O3 & POPE & VLMBias & VLMBias bias $\downarrow$ \\
\midrule
Base & -- & 41.5 & 55.7 & 52.3 & 33.5 & 61.3 & 47.2 & 84.0 & 16.6 & 41.9 \\
Fine-tuning only & 800  & 39.7 & 56.4 & 52.6 & 35.7 & 59.7 & 46.7 & 84.1 & 17.0 & 43.7 \\
Fine-tuning only & 1600 & 42.4 & 56.7 & 53.1 & 35.5 & 60.3 & 46.8 & 83.8 & 17.2 & 41.2 \\
Fine-tuning only & 2400 & 42.2 & 57.1 & 54.3 & 35.5 & 59.0 & 46.5 & 82.9 & 17.1 & 42.7 \\
\midrule
Projector only & 800  & 33.2 & 50.2 & 53.2 & 32.5 & 54.7 & 45.2 & 77.2 & 16.0 & 32.5 \\
LM only        & 800  & 41.8 & 56.5 & 53.5 & 35.0 & 60.3 & 47.1 & 84.2 & 16.7 & 39.6 \\
LM + projector & 800  & 40.1 & 54.6 & 52.8 & 35.2 & 58.3 & 47.5 & 85.0 & 16.2 & 40.9 \\
\midrule
LM only & 1600 & 43.2 & 55.7 & 52.3 & 34.8 & 60.7 & 48.3 & 84.5 & 16.6 & 40.9 \\
LM only & 2400 & 42.0 & 56.2 & 51.7 & 34.6 & 59.7 & 48.2 & 84.4 & 16.5 & 39.2 \\
\bottomrule
\end{tabular}
\end{table}

\paragraph{Run-to-run variation.}
To assess sensitivity to training seeds, we repeated the $800$-step aligned ($\lambda{=}0.5$) and fine-tuning-only ($\lambda{=}0$) runs with three seeds each. Across seeds, standard deviations are at most $0.02$ for AMR, AP, NSS, and validation cross-entropy, and range from $0.1$ to $1.8$ points across downstream benchmarks. Given the compute cost and limited observed seed variation, the other experiments report single-run values.

\subsection{Paired Statistical Comparisons}
\label{app:stats}

We compare models on examples shared by both runs, reporting differences in points (aligned minus comparison model). We compute $95\%$ paired percentile bootstrap confidence intervals over examples ($10{,}000$ resamples), recomputing each metric on every resample. To distinguish equivalence from the absence of a significant difference, we use two one-sided tests (TOST) with a $\pm3$-point margin based on the same bootstrap distribution. \Cref{tab:stats} reports the $800$-step comparisons. These intervals reflect test-set sampling, not variation across training seeds.

\begin{table}[h]
\centering
\caption{Paired comparisons at $800$ steps (percentage-point differences). POPE is evaluated using F1. TOST tests equivalence within $\pm3$ points.}
\label{tab:stats}
\scriptsize
\setlength{\tabcolsep}{3pt}
\begin{tabular}{lccc}
\toprule
Benchmark & Diff. & 95\% CI & TOST $p$ ($\pm3$) \\
\midrule
\multicolumn{4}{l}{\emph{Aligned $-$ fine-tuning only}} \\
CountBench & $+2.04$ & $[-0.41, +4.68]$ & 0.24 \\
CV-Bench 2D & $+0.14$ & $[-1.67, +1.95]$ & 0.001 \\
CV-Bench 3D & $+0.92$ & $[-0.08, +1.92]$ & $<10^{-3}$ \\
MMStar & $-0.67$ & $[-2.39, +1.05]$ & 0.004 \\
MMVP & $+0.67$ & $[-2.33, +3.67]$ & 0.074 \\
POPE & $+0.10$ & $[-0.35, +0.55]$ & $<10^{-3}$ \\
VLMBias & $-0.32$ & $[-0.93, +0.29]$ & $<10^{-3}$ \\
VLMBias bias $\downarrow$ & $-4.06$ & $[-5.06, -3.09]$ & 0.99 \\
\midrule
\multicolumn{4}{l}{\emph{Aligned $-$ base}} \\
CountBench & $+0.20$ & $[-2.44, +2.85]$ & 0.021 \\
CV-Bench 2D & $+0.83$ & $[-1.11, +2.85]$ & 0.016 \\
CV-Bench 3D & $+1.17$ & $[+0.17, +2.25]$ & $<10^{-3}$ \\
MMStar & $+1.55$ & $[-0.80, +3.93]$ & 0.11 \\
MMVP & $-1.00$ & $[-6.00, +3.67]$ & 0.22 \\
POPE & $+0.14$ & $[-0.37, +0.64]$ & $<10^{-3}$ \\
VLMBias & $+0.07$ & $[-0.57, +0.72]$ & $<10^{-3}$ \\
VLMBias bias $\downarrow$ & $-2.30$ & $[-3.38, -1.22]$ & 0.10 \\
\bottomrule
\end{tabular}
\end{table}

\subsection{Counting Analyses: Localization and Correctness}
\label{app:counting}

\paragraph{Dataset and grounding protocol.}
We construct a grounded subset of $2{,}000$ TallyQA questions~\citep{acharya2019tallyqa} whose images come from COCO~\citep{lin2015microsoftcococommonobjects}. Of these, $1{,}927$ questions across $1{,}026$ images have scorable answers and are used in all analyses below. To identify the queried COCO object category, we extract candidate object phrases with spaCy and map them to the COCO class inventory using aliases, sentence-embedding similarity, cross-encoder reranking, and lexical similarity. Localization is computed against the union of COCO instance masks for the mapped category. We constrain model answers to integers from $1$ to $9$ to separate counting accuracy from formatting. Localization is measured at the decoder position that predicts the count, before the model produces the answer.

Of the $1{,}927$ scorable questions, $1{,}591$ ($83\%$) use images that also appear in our COCONut-PanCap training split; the remaining $336$ questions involve $185$ images absent from that training split. We therefore report a separate analysis on the latter questions below.

\paragraph{Overall comparison.}
We compare the base model with the aligned $800$-step model. Alignment increases AMR on the queried object from $1.52$ to $6.18$, but counting accuracy is nearly unchanged ($53.3\%$ for the base model versus $52.6\%$ for the aligned model). We next ask whether better localization is associated with correct counting within a model, and whether the localization changes induced by alignment predict changes in correctness on the same questions.

\paragraph{Within-model associations.}
We fit logistic regressions of correctness on each standardized localization metric, adjusting for the ground-truth count (categorical) and the log mask-area fraction, with standard errors clustered by image (\Cref{tab:adjusted}). Unadjusted Pearson correlations between a localization metric and binary correctness are small ($|r|\le0.08$). After adjustment, all three metrics are positively associated with correctness in the aligned model (odds ratios $1.22$--$1.42$ per standard deviation), while only AP shows an association in the base model. These associations alone do not establish that improving localization improves counting.

\begin{table}[h]
\centering
\caption{Localization vs.\ counting correctness within each model ($n{=}1{,}927$, $1{,}026$ image clusters). OR: odds ratio per standard deviation of the metric, adjusted for count (counts $7$--$9$ merged, since the aligned model answers no question with a ground-truth count of $7$ correctly) and log mask area.}
\label{tab:adjusted}
\small
\setlength{\tabcolsep}{4pt}
\begin{tabular}{llcccc}
\toprule
Model & Metric & Raw $r$ ($p$) & OR & 95\% CI & $p$ \\
\midrule
Base & AMR & 0.00 (0.95) & 1.07 & [0.91, 1.25] & 0.42 \\
 & AP & 0.06 (0.008) & 1.23 & [1.03, 1.48] & 0.023 \\
 & NSS & $-0.00$ (0.85) & 1.04 & [0.91, 1.20] & 0.55 \\
\midrule
Aligned & AMR & 0.03 (0.19) & 1.23 & [1.01, 1.50] & 0.041 \\
 & AP & 0.08 ($<10^{-3}$) & 1.22 & [1.09, 1.37] & $<10^{-3}$ \\
 & NSS & 0.03 (0.15) & 1.42 & [1.13, 1.80] & 0.003 \\
\bottomrule
\end{tabular}
\end{table}

\paragraph{Changes induced by alignment.}
For each question, we compute the change in each localization metric (aligned minus base) and the change in correctness ($-1$, $0$, or $+1$). Of the $1{,}927$ questions, $137$ become incorrect, $123$ become correct, and $1{,}667$ are unchanged. We regress the change in correctness on the standardized metric change, controlling for the same covariates and clustering standard errors by image (\Cref{tab:paired}). No metric change significantly predicts a change in correctness.

\begin{table}[h]
\centering
\caption{Change in localization vs.\ change in correctness, per question ($n{=}1{,}927$). $\beta$: change in correctness per standard deviation of the metric change, adjusted for count and log mask area.}
\label{tab:paired}
\small
\setlength{\tabcolsep}{4pt}
\begin{tabular}{lccccc}
\toprule
Metric & Mean change & Spearman $\rho$ ($p$) & $\beta$ & 95\% CI & $p$ \\
\midrule
AMR & $+4.67$ & 0.03 (0.18) & $-0.007$ & $[-0.028, +0.014]$ & 0.53 \\
AP & $+0.35$ & 0.04 (0.10) & $+0.014$ & $[-0.004, +0.033]$ & 0.12 \\
NSS & $+1.82$ & 0.03 (0.18) & $-0.007$ & $[-0.042, +0.028]$ & 0.69 \\
\bottomrule
\end{tabular}
\end{table}

\paragraph{Additional counting checks.}
Within ground-truth count bins, AP correlates weakly with correctness for counts $1$--$3$ in both models ($r=0.11$--$0.18$); AMR and NSS are generally close to zero. Within mask-area terciles, all correlations satisfy $|r|\le0.11$. On the paired counting outcomes, the overall difference is not significant (McNemar $p=0.42$), though accuracy on single-object questions falls from $72.9\%$ to $67.5\%$ (unadjusted McNemar $p=0.006$). No ground-truth count bin shows a significant accuracy improvement in these exploratory comparisons.

\paragraph{Images absent from the COCONut-PanCap training split.}
On these $336$ questions ($185$ images), counting accuracy is $53.0\%$ for the base model and $52.1\%$ for the aligned model. The adjusted regressions of correctness change on localization change remain non-significant ($p\ge0.17$ for AMR, AP, and NSS). Rank correlations between localization changes and correctness changes are also small and non-significant ($|\rho|\le0.10$, $p\ge0.07$).

\section{Wrong-Target Controls}
\label{app:control}
To test whether downstream behavior depends on where attention is directed rather than on the presence of an alignment loss, we train two wrong-target controls. Both controls keep every training setting of the aligned $800$-step model and change only the target $\mathbf{T}_t$. \emph{Shuffle} replaces each grounded token's mask with the mask of a grounded token from a different image in the same per-GPU batch, resized to the token's mask resolution; mask sizes are preserved but the content is wrong. \emph{Rotate180} rotates each token's own mask by $180^\circ$, which is consistent within an image but places the target in the wrong location. Table~\ref{tab:control} reports the results.

The rotated control moves attention off the referenced objects, below the uniform level (AMR $0.89$), while partially fitting its own targets (AMR $4.27$). The shuffled control barely fits its targets (AMR $1.02$), so it acts as a regularizer of the same weight without a consistent target. Downstream scores remain broadly comparable to those of the base, fine-tuning-only, and true-mask models, with no consistent improvement across benchmarks. We matched $\lambda$, not the loss: the final alignment loss is higher for both controls than for the true-mask model. The rotated control also lowers the VLMBias bias rate ($36.9$ vs.\ $43.7$ for fine-tuning only) without improving accuracy ($16.1$ vs.\ $17.0$), so a lower bias rate does not require attention on the correct regions.

\begin{table}[h]
\centering
\caption{Wrong-target controls ($\lambda{=}0.5$, $800$ steps). Localization is scored on each token's own row for all models. ``Own target'' is AMR against the target each run was trained on. Final $\lambda\cdot$KL is on the validation split, against each run's own target. POPE is F1. Standard errors are about $2.2$ points for CountBench and $0.9$ for the bias rate.}
\label{tab:control}
\small
\setlength{\tabcolsep}{4pt}
\begin{tabular}{lccccc}
\toprule
 & Base & Fine-tuning only & True mask & Shuffle & Rotate180 \\
\midrule
AMR (true masks) & 1.52 & 2.00 & 15.23 & 1.33 & 0.89 \\
AP (true masks) & 0.26 & 0.32 & 0.73 & 0.40 & 0.20 \\
NSS (true masks) & 0.51 & 0.92 & 2.91 & 1.21 & $-0.08$ \\
AMR (own target) & -- & -- & 15.23 & 1.02 & 4.27 \\
val-CE $\downarrow$ & -- & 1.179 & 1.208 & 1.185 & 1.222 \\
Final $\lambda\cdot$KL & -- & -- & 0.55 & 1.41 & 0.86 \\
\midrule
CountBench & 41.5 & 39.7 & 41.8 & 42.6 & 39.1 \\
CV-Bench 2D & 55.7 & 56.4 & 56.5 & 56.1 & 55.6 \\
CV-Bench 3D & 52.3 & 52.6 & 53.5 & 54.5 & 53.3 \\
MMStar & 33.5 & 35.7 & 35.0 & 35.6 & 34.7 \\
MMVP & 61.3 & 59.7 & 60.3 & 59.7 & 59.0 \\
POPE & 84.0 & 84.1 & 84.2 & 82.9 & 84.4 \\
VLMBias & 16.6 & 17.0 & 16.7 & 16.8 & 16.1 \\
VLMBias bias $\downarrow$ & 41.9 & 43.7 & 39.6 & 41.2 & 36.9 \\
\bottomrule
\end{tabular}
\end{table}

\section{Parameter-Drift Analysis}
\label{app:drift}
\Cref{sec:analysis} summarizes the parameter-drift analysis; here we provide the computation details and supporting measurements. Unless otherwise stated, results use the $800$-step, $\lambda{=}0.5$ checkpoints.

For each fine-tuned checkpoint, we measure the relative update of each weight tensor $W$ as $\|\Delta W\|_F / \|W_{\text{init}}\|_F$. Drift is aggregated by model component, decoder layer, and attention head, with query and value projections partitioned into their $32$ head blocks. We quantify concentration across layers or heads using the Gini coefficient and agreement between runs using the Jaccard overlap of their top-$k$ sets (for two independent random top-$8$-of-$32$ sets the expected Jaccard overlap is $0.15$).

The language model changes by approximately $1\%$ relative to its initial weight norm in both the LM-only ($9.64\times10^{-3}$) and LM+projector ($9.56\times10^{-3}$) runs. At the layer level, this drift is broadly distributed across all $32$ decoder layers (Gini $0.13$ for both query and value projections). At the head level, however, drift is substantially more concentrated, with per-layer Gini coefficients reaching $0.44$; the most-updated single head (layer $11$, query head $22$) moves $3.6{\times}$ as much as its layer's mean. The identity of high-drift heads is also consistent across training configurations: among the ten layer--projection pairs with highest drift, LM-only and LM+projector select identical top-$8$ head sets in $6/10$ cells and share at least seven of the eight heads (Jaccard $\ge 7/9$) in all ten, while full fine-tuning and LoRA ($r{=}16$) overlap with Jaccard at least $0.60$ in $5/10$ cells and at least $0.45$ in $7/10$. Under independent random head sets a single cell reaches Jaccard ${\ge}0.60$ with probability $7.5\times10^{-4}$ and ${\ge}0.45$ with probability $0.012$, so these agreements are far outside what chance produces. Together, these results indicate that alignment induces a distributed layer-level update but a more selective and reproducible pattern at the attention-head level.

Drift measures parameter change rather than functional importance and should therefore be interpreted as a proxy for where adaptation occurs.

\section{LoRA Rank Sweep}
\label{app:lora}
\Cref{tab:lora} reports the full LoRA rank sweep summarized in \Cref{sec:results-lora}. We apply LoRA to the language model's attention and MLP projections with ranks $r\in\{4,16,128\}$ and learning rate $2{\times}10^{-4}$, while keeping the multimodal projector and vision tower frozen. The learning rate follows the LoRA recipe released with LLaVA-1.5~\citep{liu2024improvedbaselinesvisualinstruction}. All runs use $\lambda{=}0.5$ and train for $800$ steps. The full fine-tuning reference uses the same objective and schedule but a learning rate of $2{\times}10^{-5}$.

Localization improves monotonically with LoRA rank and exceeds full fine-tuning at every evaluated rank. At $r{=}128$, AMR reaches $19.8$, compared with $15.2$ under full fine-tuning, with corresponding improvements in AP and NSS. Because the LoRA runs use a $10{\times}$ larger learning rate, these results do not isolate the effect of low-rank parameterization from optimization scale.

\begin{table}[h]
\centering
\caption{Intrinsic localization and downstream performance (\%) for the LoRA rank sweep ($\lambda{=}0.5$, $800$ steps). LoRA uses a $10{\times}$ higher learning rate than full fine-tuning, confounding direct comparison. Higher is better except val-CE and bias ($\downarrow$).}
\label{tab:lora}
\scriptsize
\setlength{\tabcolsep}{2.5pt}
\begin{tabular}{lccccccccccccc}
\toprule
 & \multicolumn{4}{c}{Intrinsic} & \multicolumn{9}{c}{Downstream (\%)} \\
\cmidrule(lr){2-5} \cmidrule(lr){6-14}
Variant & AMR & AP & NSS & val-CE $\downarrow$ & CountBench & CV-2D & CV-3D & MMStar & MMVP & O3 & POPE & VLMBias & Bias $\downarrow$ \\
\midrule
Full fine-tuning & 15.2 & 0.73 & 2.91 & 1.208 & 41.8 & 56.5 & 53.5 & 35.0 & 60.3 & 47.1 & 84.2 & 16.7 & 39.6 \\
LoRA $r{=}4$     & 16.8 & 0.74 & 2.98 & 1.220 & 0.8  & 47.1 & 54.2 & 34.3 & 56.0 & 47.6 & 85.5 & 16.2 & 34.9 \\
LoRA $r{=}16$    & 18.2 & 0.75 & 3.06 & 1.170 & 2.0  & 48.2 & 51.8 & 35.4 & 59.3 & 48.5 & 85.4 & 15.3 & 29.0 \\
LoRA $r{=}128$   & 19.8 & 0.77 & 3.17 & 1.099 & 37.1 & 51.1 & 54.5 & 35.4 & 59.7 & 48.2 & 85.3 & 15.2 & 28.7 \\
\bottomrule
\end{tabular}
\end{table}

Despite these larger localization gains, LoRA produces no detectable consistent improvement across downstream benchmarks. Most capabilities remain broadly comparable to full fine-tuning, with three exceptions. The VLMBias bias rate falls with rank as localization rises, without a corresponding gain in accuracy: the models give fewer prior-matching answers but not more correct ones. Because these runs also differ from full fine-tuning in learning rate and validation cross-entropy ($1.099$--$1.220$), we do not interpret this trend as an effect of localization. For CountBench, the $r{=}4$ and $r{=}16$ models score anomalously poorly due to changes in answer formatting that conflict with the benchmark parser, rather than corresponding degradation across the other benchmarks. We further note a drop in CV-Bench 2D, which suffers from the same problem; its scores partially recover with increased rank.

\section{Saliency at the Predicting Position}
\label{app:predicting}
In the main experiments, $\mathbf{S}_t$ is read at the decoder position at which the grounded token $w_t$ is input. Here we instead read it at position $t-1$, the state that predicts $w_t$, both in $\mathcal{L}_{\text{align}}$ and in all localization metrics. Attention at this position is the attention that can influence the prediction of $w_t$. Everything else (data, initialization, seed, optimization, $\lambda$, evaluation) is identical to the main experiments.

AMR and NSS are $3$--$7\%$ lower and AP $1$--$3\%$ lower than in the main experiments at every training length, with the same trends: alignment improves all three metrics monotonically, while fine-tuning alone stays near the base model (Table~\ref{tab:pred-length}). Component ablation, LoRA rank sweep, and loss-weight sweep show the same patterns as in the main experiments (Table~\ref{tab:pred-other}). Downstream results (Table~\ref{tab:pred-bench}) again show no consistent improvement from alignment.

\begin{table}[h]
\centering
\caption{Localization across training length at the predicting position. AMR is the mean over held-out images (standard deviation in parentheses) with its median; AP and NSS are means.}
\label{tab:pred-length}
\small
\setlength{\tabcolsep}{4pt}
\begin{tabular}{lcccccc}
\toprule
Model & Steps & AMR & AMR median & AP & NSS & val-CE $\downarrow$ \\
\midrule
Base & -- & 1.52 (0.47) & 1.42 & 0.26 & 0.51 & -- \\
\midrule
Fine-tuning only & 200 & 1.90 (0.67) & 1.76 & 0.31 & 0.82 & 1.284 \\
 & 800 & 1.99 (0.70) & 1.84 & 0.32 & 0.91 & 1.179 \\
 & 1600 & 2.05 (0.73) & 1.90 & 0.33 & 0.96 & 1.135 \\
 & 2400 & 2.07 (0.74) & 1.92 & 0.33 & 0.98 & 1.115 \\
\midrule
Aligned & 200 & 10.14 (9.64) & 7.57 & 0.66 & 2.52 & 1.317 \\
 & 800 & 14.29 (15.93) & 10.13 & 0.71 & 2.81 & 1.208 \\
 & 1600 & 15.93 (17.96) & 11.21 & 0.73 & 2.91 & 1.162 \\
 & 2400 & 16.80 (19.03) & 11.76 & 0.74 & 2.95 & 1.141 \\
\bottomrule
\end{tabular}
\end{table}

\begin{table}[h]
\centering
\caption{Component ablation and LoRA rank sweep ($800$ steps) and loss-weight sweep ($200$ steps) at the predicting position. LoRA uses a $10{\times}$ higher learning rate than full fine-tuning.}
\label{tab:pred-other}
\small
\setlength{\tabcolsep}{4pt}
\begin{tabular}{lcccc}
\toprule
Variant & AMR & AP & NSS & val-CE $\downarrow$ \\
\midrule
\multicolumn{5}{l}{\emph{Component ablation and LoRA ($\lambda{=}0.5$, 800 steps)}} \\
Projector only & 2.23 & 0.36 & 1.36 & 1.804 \\
LM only (full fine-tuning) & 14.29 & 0.71 & 2.81 & 1.208 \\
LM + projector & 14.58 & 0.71 & 2.83 & 1.206 \\
LoRA $r{=}4$ & 15.76 & 0.72 & 2.88 & 1.223 \\
LoRA $r{=}16$ & 17.10 & 0.74 & 2.97 & 1.172 \\
LoRA $r{=}128$ & 18.64 & 0.76 & 3.07 & 1.101 \\
\midrule
\multicolumn{5}{l}{\emph{Loss weight (200 steps)}} \\
$\lambda{=}0$ & 1.90 & 0.31 & 0.82 & 1.284 \\
$\lambda{=}0.05$ & 2.55 & 0.40 & 1.37 & 1.286 \\
$\lambda{=}0.1$ & 3.71 & 0.48 & 1.76 & 1.289 \\
$\lambda{=}0.25$ & 7.52 & 0.61 & 2.31 & 1.304 \\
$\lambda{=}0.5$ & 10.14 & 0.66 & 2.52 & 1.317 \\
$\lambda{=}1$ & 11.85 & 0.68 & 2.63 & 1.341 \\
$\lambda{=}5$ & 13.68 & 0.69 & 2.71 & 1.450 \\
\bottomrule
\end{tabular}
\end{table}

\begin{table}[h]
\centering
\caption{Downstream benchmark suite (\%) at the predicting position; higher is better except the VLMBias bias rate ($\downarrow$). POPE is F1. Aligned models use $\lambda{=}0.5$.}
\label{tab:pred-bench}
\scriptsize
\setlength{\tabcolsep}{2.5pt}
\begin{tabular}{llccccccccc}
\toprule
Training & Steps & CountBench & CV-2D & CV-3D & MMStar & MMVP & SalBench O3 & POPE & VLMBias & VLMBias bias $\downarrow$ \\
\midrule
Base & -- & 41.5 & 55.7 & 52.3 & 33.5 & 61.3 & 47.2 & 84.0 & 16.6 & 41.9 \\
\midrule
Fine-tuning only & 800 & 39.7 & 56.4 & 52.6 & 35.7 & 59.7 & 46.7 & 84.1 & 17.0 & 43.7 \\
 & 1600 & 42.4 & 56.7 & 53.1 & 35.5 & 60.3 & 46.8 & 83.8 & 17.2 & 41.2 \\
 & 2400 & 42.2 & 57.1 & 54.3 & 35.5 & 59.0 & 46.5 & 82.9 & 17.1 & 42.7 \\
\midrule
Aligned & 800 & 42.2 & 57.0 & 53.0 & 34.3 & 61.7 & 47.1 & 83.9 & 16.2 & 41.5 \\
 & 1600 & 41.3 & 56.1 & 52.4 & 34.0 & 60.0 & 47.9 & 84.9 & 16.2 & 40.6 \\
 & 2400 & 42.2 & 56.6 & 52.9 & 33.4 & 58.3 & 48.3 & 84.4 & 16.3 & 40.3 \\
\bottomrule
\end{tabular}
\end{table}

\end{document}